\documentclass[10pt,conference]{IEEEtran}
\IEEEoverridecommandlockouts
\usepackage{amsmath,amssymb,bm}
\usepackage{graphicx}
\usepackage{booktabs}
\usepackage{multirow}
\usepackage{array}
\usepackage{cite}
\usepackage{url}
\usepackage{microtype}
\usepackage{balance}
\usepackage{enumitem}
\setlist{nosep,leftmargin=*}
\graphicspath{{figures/}}
\newcommand{\race}{\textsc{FedRACE}}
\newcommand{\racep}{\textsc{FedRACE-P}}
\newcommand{\E}{\mathbb{E}}
\newcommand{\cvar}{\operatorname{CVaR}}

\newtheorem{proposition}{Proposition}

\begin{document}

\title{FedRACE-P: Risk-Calibrated Personalized Federated Learning for Credit Risk under Heterogeneous Bank Portfolios}

\author{\IEEEauthorblockN{Zhaoen Qu\IEEEauthorrefmark{1}\IEEEauthorrefmark{2}, Lei Zhang\IEEEauthorrefmark{3}}
\IEEEauthorblockA{\IEEEauthorrefmark{1}College of Intelligence and Computing, Tianjin University, Tianjin, China}
\IEEEauthorblockA{\IEEEauthorrefmark{2}School of Computer Science and Informatics, University of Liverpool, Liverpool, United Kingdom\\
Z.Qu16@liverpool.ac.uk}
\IEEEauthorblockA{\IEEEauthorrefmark{3}School of Economics and Management, Beijing Jiaotong University, Beijing, China\\
zhlei@bjtu.edu.cn}
\thanks{Corresponding author: Lei Zhang.}}

\maketitle

\begin{abstract}
Cross-institution credit modeling is a natural federated learning (FL) problem: borrower records are privacy-sensitive, while portfolios differ sharply in default prevalence, exposure scale, and risk composition. Yet standard FL optimizes average predictive loss, whereas a lender consumes probability of default (PD) estimates for decisions in which miscalibration and high-exposure missed defaults can matter more than a small change in average accuracy. We propose \racep{}, a risk-aligned personalized FL framework combining exposure-weighted tail learning, Brier regularization, bounded lender-risk-aware aggregation, proximal local adaptation, and local monotone calibration. We evaluate it on three public credit benchmarks plus 216,782 mature U.S. SBA 7(a) loans naturally partitioned across 20 real lending institutions. The SBA study uses a strict out-of-time protocol (2010--2016 train, 2017 validation, 2018--2019 test), while the benchmark suite adds 5--50-client scaling, three Dirichlet heterogeneity levels, ablations, and hierarchical paired inference. On SBA, \racep{} improves mean AUPRC from 0.4357 to 0.4557 and AUROC from 0.8330 to 0.8386 over the matched FedAvg-FT personalization baseline; hierarchical 95\% intervals exclude zero for both gains. On the 150,000-borrower GMSC benchmark, it also reduces ECE from 0.119 under FedAvg to 0.017 and ES90 exposure-tail loss from 0.672 to 0.415. The results show that scalable federated credit-risk learning should be evaluated on natural institutional boundaries and temporal shift, not only synthetic non-IID partitions or pooled ranking.
\end{abstract}


\section{Introduction}
Credit scoring is not merely a binary classification task. Classical work treats the score as an input to lending decisions with asymmetric economic consequences, while empirical studies of credit-card default emphasize the value of predicting a usable probability of default rather than only assigning a good/bad label \cite{hand1997,baesens2003,yeh2009}. Modern nonlinear models can improve discrimination, but large benchmark studies show that results depend strongly on class imbalance, validation design, and the economic structure of error \cite{khandani2010,lessmann2015,brown2012}. Reviews of machine-learning credit scoring likewise argue that predictive accuracy alone is insufficient for deployment-oriented risk assessment \cite{louzada2016,bussmann2021,dumitrescu2022}.

The data architecture creates a second difficulty. Banks, subsidiaries, fintech platforms, and regional lenders often hold complementary borrower portfolios but cannot simply pool microdata. Federated learning (FL) enables collaborative optimization without centralizing raw examples, and secure aggregation can further hide individual updates from the server \cite{mcmahan2017,kairouz2021,bonawitz2017}. However, cross-bank data are strongly non-IID: default prevalence, borrower age, credit limits, delinquency patterns, and product exposures vary by institution. Algorithms such as FedProx and SCAFFOLD address optimization drift, while agnostic and fairness-oriented FL reconsider whose loss should dominate aggregation \cite{fedprox2020,scaffold2020,afl2019}. Personalized FL further allows local models to deviate from a single global solution \cite{qffl2020,pfedme2020,ditto2021}.

Credit risk adds a gap that these methods do not directly close. Two federated models may rank borrowers similarly yet produce very different PD scales, and a high-exposure missed default should not be treated identically to a small exposure. Calibration methods show that strong classifiers can produce unreliable probabilities, while proper scoring rules make probability quality measurable \cite{guo2017,brier1950,niculescu2005}. In parallel, CVaR and coherent-risk theory provide tools for emphasizing adverse tails rather than only average loss \cite{rockafellar2000,artzner1999}. This combination is especially relevant for imbalanced default prediction, where AUPRC can be more informative than ROC-only reporting \cite{saito2015,davis2006}.

Existing financial FL studies demonstrate that decentralized credit scoring is feasible and that knowledge transfer, multi-party computation, privacy mechanisms, and adaptive models can improve collaboration \cite{lee2023,he2023,wang2024}. Reviews and recent finance-specific frameworks increasingly address heterogeneous clients, differential privacy, and secure computation \cite{oualid2023,li2024credit,naresh2026}. Very recent credit-specific FL also combines attention and adaptive privacy in multi-party finance settings \cite{xie2026}. The unresolved issue is objective alignment: most work is still judged mainly by accuracy/AUC or privacy overhead, not by whether a local bank receives calibrated PDs while avoiding high-exposure tail misses.

\begin{figure*}[t]
\centering
\includegraphics[width=0.98\textwidth]{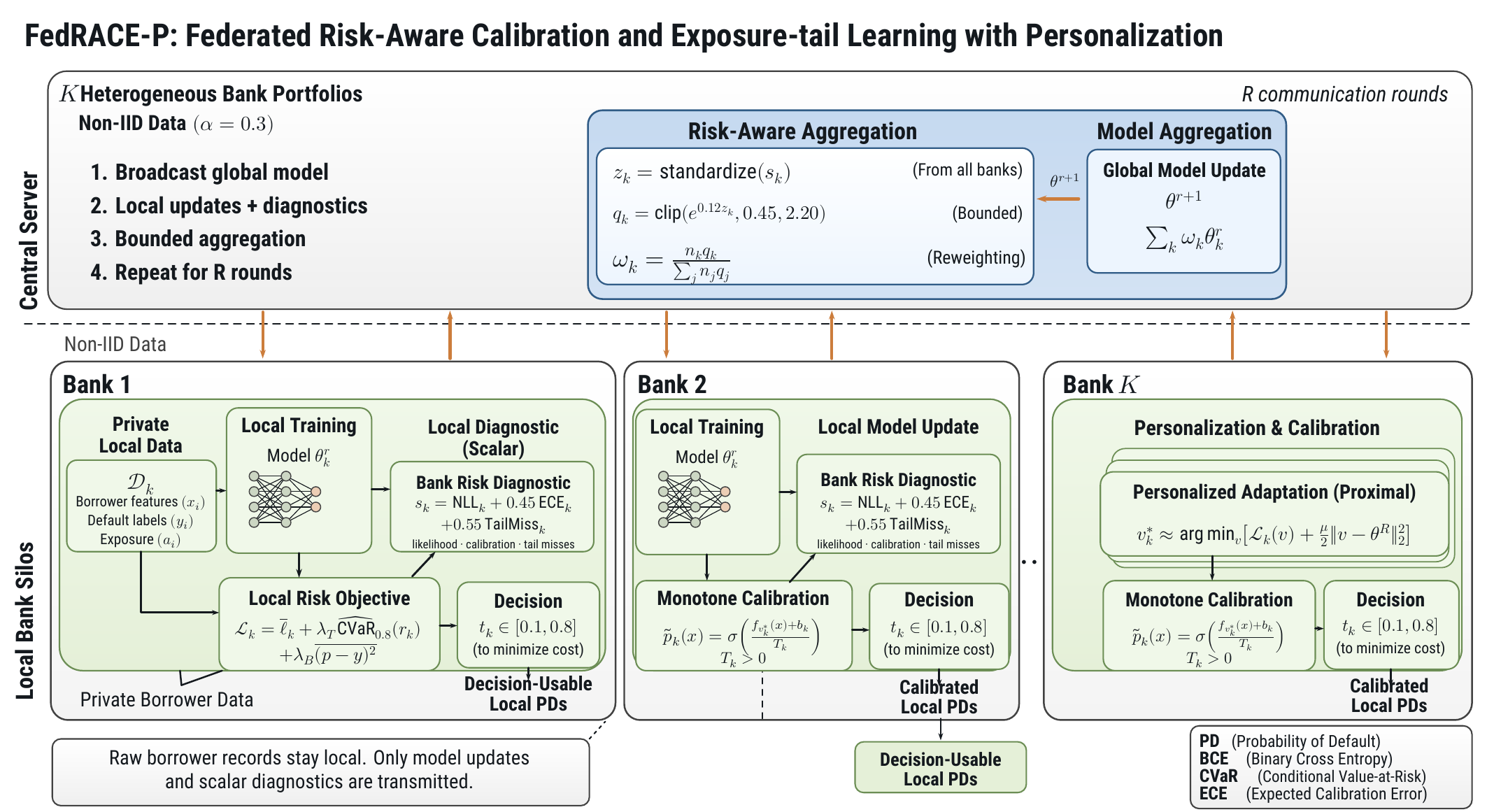}
\caption{Architecture of \racep{}. Borrower records remain inside heterogeneous bank silos. Each bank performs local risk-aware learning and transmits only model updates and scalar diagnostics; the server applies bounded risk-aware aggregation, after which each bank performs proximal personalization, monotone PD calibration, and local decision-threshold selection.}
\label{fig:framework}
\end{figure*}

We introduce \racep{} (Federated Risk-Aware Calibration and Exposure-tail Learning with Personalization). The design has four linked components: (i) exposure-sensitive local CVaR regularization plus a Brier term; (ii) bounded server reweighting driven by bank-level likelihood, calibration, and tail-miss diagnostics; (iii) proximal bank-specific adaptation after global training; and (iv) local monotone PD calibration and exposure-sensitive threshold selection. Fig.~\ref{fig:framework} summarizes the workflow.

Our main contributions are:
\begin{itemize}
\item a federated credit-risk objective that separates discrimination, PD reliability, and exposure-tail error rather than treating all borrower mistakes equally;
\item a bounded risk-aware aggregation rule whose diagnostic contribution cannot create unbounded client influence, together with a finite-sample concentration bound showing that clipping preserves the usual $O(m^{-1/2})$ risk-estimation rate, followed by proximal personalized adaptation;
\item a four-dataset evaluation including 216,782 SBA 7(a) loans with natural lender identities and out-of-time testing, plus 5--50-client scaling, three synthetic non-IID regimes, five-seed experiments, ablations, and hierarchical paired inference;
\item evidence that the strongest gains over a matched personalization baseline concentrate in calibration and exposure-tail reliability rather than an implausible across-the-board AUC advantage.
\end{itemize}

\section{Related Work}
\subsection{Credit scoring and probabilistic risk}
Traditional credit scoring links statistical prediction to downstream financial decisions, so model quality depends on the loss structure and on the meaning of the output score \cite{hand1997,baesens2003,yeh2009}. Large empirical comparisons show that nonlinear learners can exploit interactions overlooked by simple scorecards, but their relative gains change with sample design and class imbalance \cite{khandani2010,lessmann2015,brown2012}. Broader reviews therefore recommend evaluating multiple dimensions of risk-model performance rather than reporting one accuracy statistic \cite{louzada2016,bussmann2021,dumitrescu2022}.

Probability calibration is particularly important because pricing, provisioning, and expected-loss calculations consume PD values rather than only ranks. Neural classifiers can be systematically over- or under-confident, and calibration can improve the mapping from score to observed event frequency without changing rank order \cite{guo2017,niculescu2005,brier1950}. For rare defaults, PR-based metrics provide a complementary view to ROC curves \cite{saito2015,davis2006}. Tail-sensitive objectives add another axis: CVaR minimizes expected loss in an adverse region of the distribution, while coherent-risk theory explains why tail emphasis is economically meaningful under asymmetric downside \cite{rockafellar2000,artzner1999}.

\subsection{Federated heterogeneity and personalization}
FedAvg is communication-efficient but implicitly averages local objectives according to client sample size, which can be problematic under non-IID populations \cite{mcmahan2017,kairouz2021}. FedProx stabilizes heterogeneous local optimization, SCAFFOLD corrects client drift, and AFL emphasizes performance under unknown target mixtures \cite{fedprox2020,scaffold2020,afl2019}. Fairness-aware FL further shifts attention from global average utility toward under-served clients \cite{qffl2020}.

A single global model can nevertheless remain structurally wrong for a particular institution. Personalized methods such as pFedMe and Ditto explicitly learn client-specific solutions around shared information, while federated multi-task learning models each client as a related task \cite{pfedme2020,ditto2021,smith2017}. Federated cross-domain generative recommendation provides another application of personalized federation \cite{liu2026fedcgr}. These approaches motivate personalization in cross-bank risk but do not by themselves specify what a bank-risk objective should protect in the probability tail.

\subsection{Federated credit risk}
Financial FL research has moved from proof-of-concept decentralized scoring toward models that account for multi-party information and heterogeneity. Lee et al. study FL for credit-risk assessment, He et al. develop privacy-preserving decentralized credit scoring, and Wang et al. introduce knowledge transfer for federated credit scoring \cite{lee2023,he2023,wang2024}. A systematic review identifies data heterogeneity, privacy, and evaluation design as continuing barriers, while later work proposes richer federated feature fusion for financial credit assessment \cite{oualid2023,li2024credit}.

Recent work adds explicit privacy controls. Naresh and Ayyappa compare standard, differentially private, and homomorphically encrypted FL for credit risk, while Xie and Zhang combine attention with adaptive differential privacy in rural finance \cite{naresh2026,xie2026}. These studies strengthen privacy and representation, but leave room for a complementary question: after collaboration succeeds technically, are the resulting local PDs calibrated and are high-exposure missed defaults controlled? \racep{} targets that decision-quality layer rather than proposing another cryptographic protocol.

\section{FedRACE-P}
\subsection{Problem formulation}
Bank $k\in\{1,\ldots,K\}$ owns $\mathcal D_k=\{(x_{ki},y_{ki},a_{ki})\}_{i=1}^{n_k}$, where $x$ is a borrower vector, $y\in\{0,1\}$ is default, and $a>0$ is an exposure proxy. A network $f_\theta$ produces $p_\theta(x)=\sigma(f_\theta(x))$. Standard FedAvg approximately minimizes
\begin{equation}
\min_\theta\sum_k \frac{n_k}{\sum_jn_j}\,\E_{P_k}\!\left[\ell_{\rm BCE}(y,p_\theta(x))\right].
\label{eq:fedavg}
\end{equation}
This objective ignores whether a bank's PD scale is reliable and whether its most costly missed defaults are concentrated in large exposures.

For reporting, we use an exposure-normalized asymmetric decision cost
\begin{equation}
C_k(t)=\frac{1}{|V_k|}\sum_{i\in V_k}\tilde a_{ki}\left[5y_{ki}\mathbb I(p_{ki}<t)+(1-y_{ki})\mathbb I(p_{ki}\ge t)\right],
\label{eq:cost}
\end{equation}
where $\tilde a=a/\bar a_k$. The 5:1 ratio follows the classic German Credit cost setting and is treated as a common experimental scenario, not as a regulatory LGD model.

\subsection{Why average loss is insufficient for bank PDs}
The proposed objective is motivated by a separation between \emph{ranking}, \emph{probability scale}, and \emph{exposure-sensitive downside}. These three quantities are related but not interchangeable. A monotone transformation can leave every borrower rank unchanged while substantially altering the numeric PDs used in pricing or expected-loss calculations. Conversely, a model can be well calibrated on average while assigning too little probability to a small set of high-exposure defaults. For heterogeneous portfolios, a single global average can therefore hide the exact cases that matter most to an individual bank.

To make the distinction explicit, consider a generic exposure-weighted probability error
\begin{equation}
\mathcal R_{\rm EWB}(\theta)=
\frac{\E[\tilde a\{p_\theta(x)-y\}^2]}{\E[\tilde a]},
\label{eq:ewb}
\end{equation}
and a missed-default severity variable $M=\tilde a\,y(1-p_\theta(x))$. The former asks whether probability errors are small where exposure is large; the latter asks whether the adverse upper tail contains confident misses on defaulted borrowers. Neither objective can be recovered from AUROC alone. This motivates the three-part local loss in (\ref{eq:local}): BCE retains ordinary discrimination, Brier regularization penalizes unreliable PD scale, and exposure-weighted CVaR concentrates gradient mass on adverse default-sensitive observations. The construction is intentionally conservative: the risk terms are regularizers around a standard classifier rather than replacements for the empirical likelihood.

This decomposition also clarifies what \racep{} does \emph{not} claim. The exposure proxies used in our public benchmarks are not regulatory exposure-at-default or loss-given-default estimates, so the framework is not an internal-ratings-based capital model. Instead, it is a learning architecture for situations in which the economic severity of a miss increases with a bank-specific exposure proxy. The same machinery can be paired with institution-specific EAD/LGD estimates when those variables are available.

\subsection{Exposure-tail local objective}
Let $\ell_{ki}$ be BCE and normalize/clamp local exposure as $\bar a_{ki}=\mathrm{clip}(a_{ki}/\bar a_k,0.25,4)$. Define
\begin{equation}
r_{ki}=\ell_{ki}(1+\rho y_{ki}\bar a_{ki}), \qquad \rho=0.10.
\end{equation}
The local objective is
\begin{equation}
\mathcal L_k(\theta)=\overline{\ell}_k+\lambda_T\widehat{\cvar}_{0.8}(r_k)+\lambda_B\overline{(p-y)^2},
\label{eq:local}
\end{equation}
with $\lambda_T=\lambda_B=0.03$. The CVaR term is implemented as the mean of the largest 20\% of local $r_{ki}$. BCE still dominates ordinary discrimination; Brier regularization shapes probability reliability; exposure-CVaR gives extra weight to the worst default-sensitive losses.

\subsection{Bounded bank-risk aggregation}
After a local update, each bank evaluates a private validation set and returns a scalar diagnostic
\begin{equation}
s_k={\rm NLL}_k+0.45\,{\rm ECE}_k+0.55\,{\rm TailMiss}_k,
\end{equation}
where ${\rm TailMiss}_k=|V_k|^{-1}\sum_{i\in V_k}\bar a_{ki}y_{ki}(1-p_{ki})$. With $z_k$ the standardized diagnostic, the server uses
\begin{equation}
\begin{aligned}
q_k&=\mathrm{clip}(e^{0.12z_k},0.45,2.20),\\
\omega_k&=\frac{n_kq_k}{\sum_j n_jq_j},\qquad
\theta^{r+1}=\sum_k\omega_k\theta_k^r.
\end{aligned}
\label{eq:agg}
\end{equation}
Because $q_k$ is clipped, $\omega_i/\omega_j\le(n_i/n_j)(2.20/0.45)$. Thus a poorly served bank can receive more influence without one noisy diagnostic taking control of the federation.

\subsection{Personalization and calibration}
After $R$ rounds, bank $k$ adapts the global model through
\begin{equation}
v_k^*\approx\arg\min_v\left[\mathcal L_k(v)+\frac{\mu}{2}\|v-\theta^R\|_2^2\right],\quad \mu=0.05.
\label{eq:pers}
\end{equation}
It then fits two scalar calibration parameters on validation logits,
\begin{equation}
\tilde p_k(x)=\sigma\!\left(\frac{f_{v_k}(x)+b_k}{T_k}\right),\quad T_k>0.
\label{eq:cal}
\end{equation}
The transform is strictly monotone, so post-hoc calibration cannot improve AUROC/AUPRC by reordering borrowers. Finally, $t_k\in[0.1,0.8]$ is chosen on the validation set to minimize (\ref{eq:cost}). Communication remains $O(KP)$ per round, the same asymptotic order as FedAvg; diagnostics add only $O(K)$ server work, and personalization adds no communication rounds.

\subsection{Structural properties}
Three structural properties are useful for interpreting the method. They are design guarantees and finite-sample stability results rather than asymptotic convergence claims.

\begin{proposition}[Bounded diagnostic influence]
Let $q_k\in[q_{\min},q_{\max}]$ with $0<q_{\min}\le q_{\max}$. Under (\ref{eq:agg}), for any banks $i,j$,
\begin{equation}
\frac{\omega_i}{\omega_j}
=\frac{n_iq_i}{n_jq_j}
\le \frac{n_i}{n_j}\frac{q_{\max}}{q_{\min}}.
\end{equation}
Hence a finite diagnostic perturbation cannot give one client unbounded aggregation leverage.
\end{proposition}
\emph{Proof.} Normalization in (\ref{eq:agg}) cancels in the ratio, and clipping directly gives $q_i/q_j\le q_{\max}/q_{\min}$. With the values used here, the diagnostic multiplier is bounded by $2.20/0.45\approx4.89$. \hfill$\square$

\begin{proposition}[Rank preservation under local calibration]
For $T_k>0$, the map $g_k(z)=\sigma((z+b_k)/T_k)$ is strictly increasing. Therefore, for any two borrowers $i,j$, $f_{v_k}(x_i)>f_{v_k}(x_j)$ iff $\tilde p_k(x_i)>\tilde p_k(x_j)$. Post-hoc calibration alone leaves AUROC and AUPRC unchanged.
\end{proposition}
\emph{Proof.} Both the positive-temperature affine transformation and the sigmoid are strictly increasing. Thus all pairwise score orderings are preserved. \hfill$\square$

\begin{proposition}[Finite-sample stability of clipped risk weighting]
Let $\pi_k=n_k/\sum_j n_j$, and let $R_k=\E[\phi_k]$ and $\widehat R_k$ denote the population and empirical values of any client-level risk statistic $\phi_k\in[0,B]$ computed from $m_k$ independent evaluation examples. Under $q_k\in[q_{\min},q_{\max}]$, with probability at least $1-\delta$,
\begin{equation}
\left|\sum_k\omega_kR_k-\sum_k\omega_k\widehat R_k\right|\le
\frac{q_{\max}}{q_{\min}}\sum_k\pi_k B\sqrt{\frac{\log(2K/\delta)}{2m_k}}.
\label{eq:genbound}
\end{equation}
Thus bounded risk-aware reweighting retains the $O(m_k^{-1/2})$ concentration rate; clipping limits the worst-case multiplicative price relative to sample-size weighting to $q_{\max}/q_{\min}$.
\end{proposition}
\emph{Proof.} A union bound over the $K$ client evaluation sets gives $|R_k-\widehat R_k|\le B\sqrt{\log(2K/\delta)/(2m_k)}$ simultaneously. From (\ref{eq:agg}), $\omega_k=\pi_kq_k/\sum_j\pi_jq_j\le(q_{\max}/q_{\min})\pi_k$. Substitution and the triangle inequality yield (\ref{eq:genbound}). \hfill$\square$

The rank-preservation property is particularly important for attribution. If calibration reduces ECE or Brier while AUPRC is unchanged, the gain is genuinely a probability-scale correction. Any AUPRC improvement of \racep{} over FedAvg-FT must instead arise from the risk-aware federated training and/or the personalized model adaptation that precedes calibration.

\subsection{Execution and communication profile}
Let $P$ denote the number of trainable parameters. A FedAvg round communicates one $P$-parameter model to and from each participating client. \race{} adds three scalar diagnostics per bank and no extra communication round. The personalized adaptation, calibrator, and threshold are fitted locally after the final broadcast and are never uploaded. Thus the leading communication term remains $2RKP$ floating-point values, with only $3RK$ additional scalars. Table~\ref{tab:components} separates the roles of the principal comparison methods and prevents the risk-aware terms from being conflated with personalization.

\begin{table}[t]
\caption{Component-level comparison of principal federated variants.}
\label{tab:components}
\centering
\scriptsize
\setlength{\tabcolsep}{3.2pt}
\begin{tabular}{lcccc}
\toprule
Method & Tail loss & Risk agg. & Personal. & Calibration\\
\midrule
FedAvg & -- & -- & -- & --\\
FedAvg-Cal & -- & -- & -- & Yes\\
FedAvg-FT & -- & -- & Yes & Yes\\
\race{} & Yes & Yes & -- & Yes\\
\racep{} & Yes & Yes & Yes & Yes\\
\bottomrule
\end{tabular}
\end{table}

\section{Experimental Design}
\subsection{Datasets and federation construction}
We use three public credit benchmarks and one naturally partitioned lender dataset. Taiwan Default of Credit Card Clients contains 30,000 customers with a 22.1\% next-month default rate; credit limit is the exposure proxy \cite{ucitaiwan}. German Credit contains 1,000 borrowers, 20 raw attributes, and a 30\% bad-credit share; loan amount is the exposure proxy \cite{germanuci}. Give Me Some Credit (GMSC) contributes 150,000 labeled borrowers with a 6.684\% two-year serious-delinquency rate \cite{gmsc}. For GMSC, median imputation and 0.5/99.5 percentile clipping are applied to numeric predictors; monthly income multiplied by a capped debt ratio forms a debt-service exposure proxy.

To address the external-validity weakness of synthetic bank assignment, we add the U.S. Small Business Administration (SBA) 7(a) FOIA loan-level data \cite{sbafoia}. The FY2010--FY2019 source file contains 545,751 records. We retain mature loans whose status is either paid in full (P I F) or charged off (CHGOFF), define charge-off as default, and select the 20 largest lending institutions satisfying only volume-based split requirements (at least 500 historical training, 100 validation, and 150 test loans). This produces 216,782 loans with an 8.46\% default rate and 20 \emph{natural} clients. Lender identity is defined by FDIC number when available and otherwise the SBA lender name; it is used only to form silos, never as a predictive feature. Gross approval is the exposure measure. Sixteen application-time raw variables are encoded into 114 predictors using preprocessing fitted only on historical training years.

\begin{table}[t]
\caption{Credit datasets and main federation settings. SBA uses natural lender boundaries; the other three use synthetic non-IID silos.}
\label{tab:data}
\centering
\footnotesize
\begin{tabular}{lrrrr}
\toprule
Dataset & $N$ & Predictors & Default & Main $K$\\
\midrule
German & 1,000 & 20 raw & 30.0\% & 5\\
Taiwan & 30,000 & 23 & 22.1\% & 10\\
GMSC & 150,000 & 10 & 6.684\% & 10\\
SBA 7(a) & 216,782 & 114 enc. & 8.46\% & 20\\
\bottomrule
\end{tabular}
\end{table}

For Taiwan, German, and GMSC, we retain the controlled synthetic federation because it permits systematic heterogeneity and client-count sweeps. Within joint risk strata, observations are allocated with a symmetric Dirichlet draw; the main concentration is $\alpha=0.3$, with $\alpha\in\{0.1,1.0\}$ for GMSC stress testing and $K\in\{5,10,20,50\}$ for scaling. Each synthetic bank uses a 70/15/15 local train/validation/test split. The SBA experiment is deliberately different: lender membership is observed, not generated, and time provides the split. Loans approved in 2010--2016 form local training sets, 2017 loans form local validation/calibration sets, and 2018--2019 loans form the out-of-time test. Across the 20 selected lenders, overall default rates range from 3.2\% to 23.5\%, and test-period rates range from 3.8\% to 23.5\%, creating real cross-institution heterogeneity without Dirichlet construction.

\subsection{Baselines, implementation, and metrics}
All neural methods share an input-$48$-$24$-$1$ MLP with ReLU, LayerNorm, and 0.05 dropout. We compare Local, Centralized (where computationally included), FedAvg, FedProx, an AFL-style robust baseline, FedAvg with calibration, FedAvg-FT with the same personalization/calibration budget, \race{} without full personalization, and \racep{}. Main experiments use seeds 11, 22, 33, 44, 55. GMSC uses 10 communication rounds; client-scaling experiments use a fixed common budget. The GMSC network has 1,825 trainable parameters (7.3 KB in FP32), keeping communication effects interpretable rather than hidden by a huge backbone.

We report AUROC and AUPRC for ranking, ten-bin ECE and Brier for PD reliability, exposure-weighted Brier (EWB), Cost$_5$, and ES90. For $m_i=\tilde a_i y_i(1-p_i)$, ES90 is the mean $m_i$ in the upper empirical decile. Lower ECE/EWB/ES90 are better. We also report the share of default exposure captured in the top 10\% of predicted risk. Paired inference uses a hierarchical bootstrap over seeds and banks, with Wilcoxon signed-rank as a secondary check \cite{wilcoxon1945}.

\subsection{Evaluation protocol and leakage control}
The experimental protocol separates model fitting from local decision adaptation. On the three synthetic benchmark federations, each bank receives a fixed 70/15/15 train/validation/test partition. On SBA, the corresponding roles are assigned chronologically: 2010--2016 for federated fitting, 2017 for diagnostics/calibration/threshold selection, and 2018--2019 for final evaluation. In every case, federated parameter updates use only local training observations; reported metrics are computed once on held-out local test observations. FedAvg-FT receives the same post-federation personalization and calibration budget as \racep{}, making it a deliberately strong control for the question ``does risk-aware learning add anything beyond local fine-tuning?''

All methods within a dataset share architecture, client boundaries, seed, communication budget, preprocessing, and metric code. For the synthetic benchmarks, seeds vary both initialization and the non-IID allocation; for SBA, the 20 real lender boundaries and temporal splits are fixed and seeds vary only model stochasticity. For GMSC scaling, the global sample count is held at 150,000 while $K$ varies, whereas the Dirichlet experiment holds $K=10$ and changes only allocation concentration. The SBA experiment therefore supplies a qualitatively different robustness test: natural institution identity plus out-of-time generalization rather than another synthetic heterogeneity draw.

Because schemas differ, feature preprocessing is dataset-specific but fixed across methods within a dataset. Comparisons are therefore within-dataset rather than claims that raw AUPRC values are comparable across German, Taiwan, GMSC, and SBA. The evaluation unit for hierarchical inference is lender-within-seed. On SBA this yields 100 paired lender-seed observations over five seeds and 20 fixed institutions, directly testing whether gains recur across real lender boundaries rather than being driven by one pooled test population.

\section{Results}
\subsection{Benchmark and real-lender main results}
Table~\ref{tab:main} reports the core comparison. On the three controlled benchmark federations, \racep{} improves discrimination over FedAvg while substantially reducing several calibration/tail errors. On GMSC, AUPRC rises from 0.3933 to 0.4141, ECE falls from 0.1191 to 0.0170, and ES90 from 0.6716 to 0.4146. More importantly for external validity, the natural-lender SBA experiment preserves the ranking gain under a strict temporal holdout: relative to FedAvg-FT, AUPRC rises from 0.4357 to 0.4557 and AUROC from 0.8330 to 0.8386. SBA calibration is harder under year-to-year shift, so we do not claim uniform ECE dominance; the real-lender result instead tests whether risk-aware personalization improves discrimination and exposure capture when institution membership is observed rather than synthesized.

\begin{table*}[t]
\caption{Five-seed main results. SBA clients are 20 real lending institutions with out-of-time testing; the other datasets use controlled synthetic non-IID silos. Higher is better for AUROC/AUPRC and lower is better for ECE, Cost$_5$, EWB, and ES90.}
\label{tab:main}
\centering
\scriptsize
\setlength{\tabcolsep}{4.2pt}
\begin{tabular}{llcccccc}
\toprule
Dataset & Method & AUROC & AUPRC & ECE$\downarrow$ & Cost$_5\downarrow$ & EWB$\downarrow$ & ES90$\downarrow$\\
\midrule
\multirow{3}{*}{German} & FedAvg & .7813 & .6480 & .2097 & .6549 & .1865 & .9660\\
& FedAvg-FT & .7922 & .6746 & \textbf{.1436} & .4773 & .1516 & .7874\\
& \racep{} & \textbf{.7962} & \textbf{.6790} & .1477 & \textbf{.4549} & \textbf{.1463} & \textbf{.7566}\\
\midrule
\multirow{3}{*}{Taiwan} & FedAvg & .7293 & .5043 & .0771 & .5471 & .1307 & .9946\\
& FedAvg-FT & .7668 & .5405 & .0403 & \textbf{.5054} & .1201 & .9453\\
& \racep{} & \textbf{.7678} & \textbf{.5421} & \textbf{.0379} & .5093 & \textbf{.1193} & \textbf{.9393}\\
\midrule
\multirow{3}{*}{GMSC} & FedAvg & .8157 & .3933 & .1191 & .2608 & .1155 & .6716\\
& FedAvg-FT & .8318 & .4124 & \textbf{.0168} & \textbf{.2401} & .0785 & .4167\\
& \racep{} & \textbf{.8337} & \textbf{.4141} & .0170 & .2424 & \textbf{.0782} & \textbf{.4146}\\
\midrule
\multirow{3}{*}{SBA 7(a)} & FedAvg & .8143 & .3848 & \textbf{.0691} & .2469 & \textbf{.0530} & .2709\\
& FedAvg-FT & .8330 & .4357 & .0877 & .2418 & .0541 & .2014\\
& \racep{} & \textbf{.8386} & \textbf{.4557} & .0863 & \textbf{.2384} & .0535 & \textbf{.1999}\\
\bottomrule
\end{tabular}
\end{table*}

The matched FedAvg-FT comparison is deliberately harder and prevents attributing every gain to personalization. On GMSC, its ranking is already close to \racep{}: paired bank-seed AUPRC improves by only 0.00170 (95\% CI $[0.00091,0.00244]$), while EWB and ES90 remain significantly lower. This supports a narrow benchmark claim: once both models personalize, the extra synthetic-silo benefit of risk-aware training concentrates mainly in exposure-sensitive probability quality rather than a dramatic ranking jump.

\begin{figure*}[t]
\centering
\includegraphics[width=0.98\textwidth]{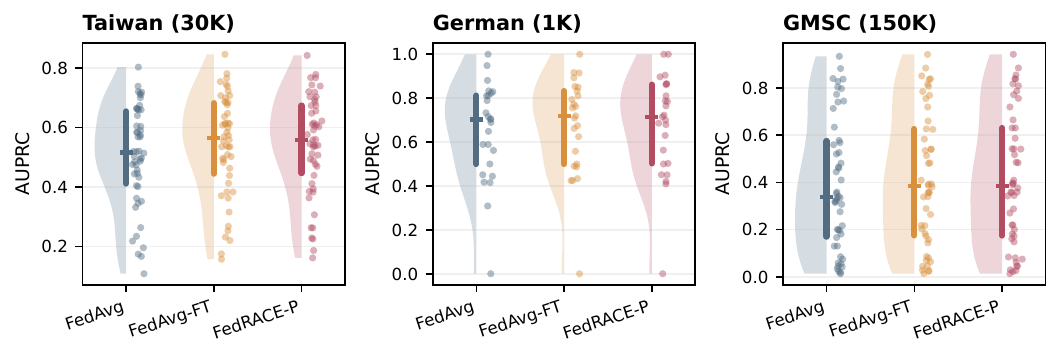}
\caption{Client-level AUPRC rainclouds on the three controlled benchmark federations. Density, quartile markers, and individual bank-seed points expose cross-silo variation hidden by a mean-only table. The separate SBA experiment below uses observed lender boundaries rather than a Dirichlet allocation.}
\label{fig:rain}
\end{figure*}

\begin{figure*}[!t]
\centering
\includegraphics[width=0.98\textwidth]{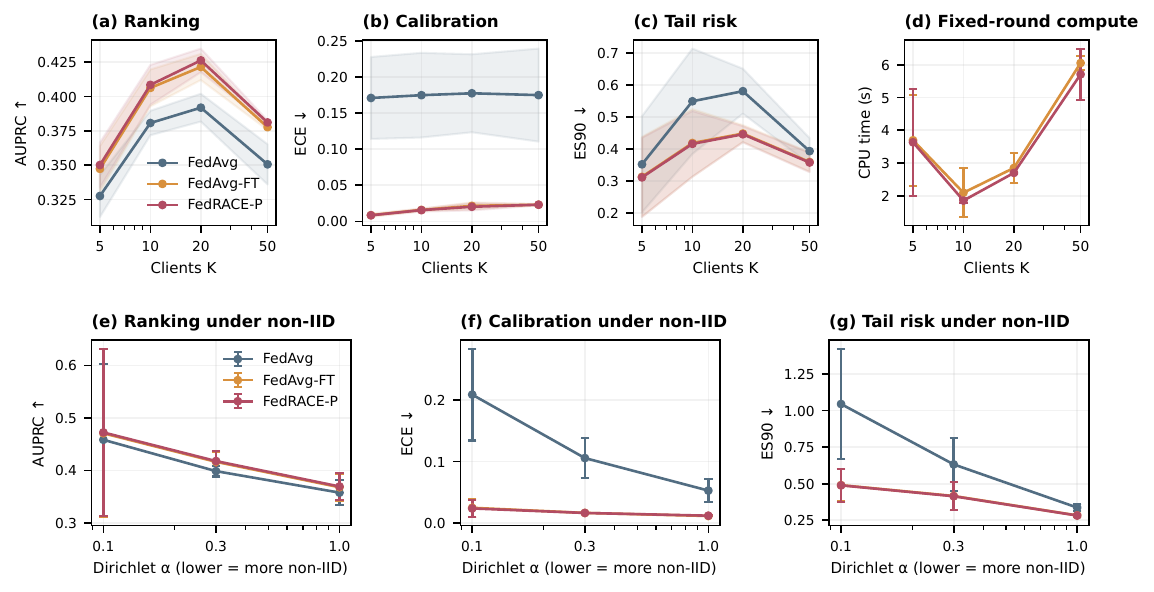}
\caption{GMSC stress suite over three seeds. Top: client-count scaling from $K=5$ to $50$ for ranking, calibration, exposure-tail loss, and fixed-round CPU time. Bottom: Dirichlet heterogeneity stress at $K=10$; smaller $\alpha$ denotes stronger non-IID allocation. Bands/error bars show between-seed variation.}
\label{fig:stress}
\end{figure*}

\subsection{Natural-lender and out-of-time validation}
The SBA experiment directly addresses the central external-validity concern of benchmark FL studies. Client membership is the observed lending institution, selection is based on loan volume and split sufficiency rather than outcomes, and the test period occurs strictly after training and calibration. The 20 lenders span more than a sevenfold range in overall default prevalence (3.2\%--23.5\%), so the federation contains genuine portfolio heterogeneity rather than a synthetic label-skew recipe.

\begin{figure}[t]
\centering
\includegraphics[width=\columnwidth]{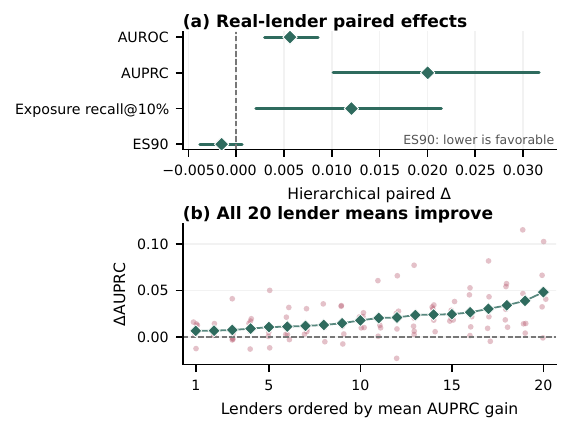}
\caption{Natural-lender robustness on SBA. (a) Hierarchical 95\% paired intervals for 100 lender-seed pairs. (b) Five-seed AUPRC deltas by observed lending institution; faint points are seed-level differences and diamonds are lender means. All 20 lender means are positive, showing that the aggregate gain is not driven by a small subset of institutions.}
\label{fig:sba}
\end{figure}

Against the matched FedAvg-FT control, \racep{} improves mean AUPRC by 0.0200 with hierarchical 95\% CI $[0.0101,0.0317]$ and AUROC by 0.00562 $[0.00296,0.00856]$. Top-decile default-exposure recall also rises by 0.0120 $[0.00207,0.02146]$. Averaging each lender over five seeds, \racep{} improves both AUPRC and AUROC for all 20 of 20 institutions (Fig.~\ref{fig:sba}). ES90 is slightly lower than FedAvg-FT on average (0.1999 vs. 0.2014), but its interval overlaps zero, so we do not claim a significant tail advantage in this out-of-time setting. This distinction is important: the real-lender study strengthens the ranking/generalization evidence without rewriting a null calibration or tail result as a win.

\subsection{Scaling and non-IID stress}
A Big Data federation should not depend on one client count. Fig.~\ref{fig:stress} varies GMSC from 5 to 50 clients under the same 150K observations. \racep{} remains competitive with FedAvg-FT in AUPRC while retaining low ECE and tail loss. At $K=50$, mean AUPRC is 0.3812 for \racep{} versus 0.3777 for FedAvg-FT and 0.3506 for FedAvg; ES90 is 0.3579 versus 0.3595 and 0.3934, respectively. The fixed-round CPU experiment grows to about 5.7 s for \racep{} at 50 clients in our local simulation, comparable to the matched FedAvg-FT path. Since the proposed server diagnostic is scalar per client, the communication order remains that of FedAvg.
 With 1,825 FP32 parameters, one model payload is 7.3 KB. Counting one broadcast and one upload per client, ten rounds require approximately 0.73, 1.46, 2.92, and 7.30 MB at $K=5,10,20,50$, respectively. \race{} adds only three validation scalars per client-round (NLL, ECE, and tail miss), below 0.1\% of the model traffic even at $K=50$; personalization is post-federation and adds no network payload.

Heterogeneity stress varies Dirichlet $\alpha$ at $K=10$. Lower $\alpha$ creates more concentrated bank portfolios. At $\alpha=0.1$, \racep{} achieves AUPRC 0.4722, ECE 0.0238 and ES90 0.4887, compared with FedAvg's 0.4582, 0.2087 and 1.0444. At $\alpha=1.0$, the corresponding values are 0.3692, 0.0120 and 0.2824, versus 0.3575, 0.0528 and 0.3368 for FedAvg. The lower row of Fig.~\ref{fig:stress} shows that the calibration advantage is largest when portfolios are most heterogeneous, exactly where a global PD surface is least trustworthy.

\subsection{Operational interpretation of the gains}
The strongest comparison, FedAvg-FT, is intentionally close to \racep{} in ordinary ranking. On GMSC, mean top-decile default-exposure recall is 0.4568 for FedAvg-FT and 0.4570 for \racep{}; on Taiwan the corresponding values are 0.1906 and 0.1923. Thus the lower ES90 of \racep{} is not explained by a dramatic reshuffling that simply moves more defaults into the first risk decile. Instead, it is primarily a reduction in the \emph{severity} of the remaining high-exposure misses and in their probability error. This is consistent with the rank-preservation result above: local calibration can repair the PD scale while leaving the borrower ordering intact.

The German benchmark also shows why a portfolio-aware paper should avoid claiming universal dominance of every metric. Local training attains a lower average ES90 than the federated variants on this small dataset, while its across-seed variability and data efficiency are less attractive. With only 1,000 records split among five silos, the federation trades some local specialization against cross-bank statistical sharing. On the larger Taiwan and GMSC data, personalization recovers much of the institution-specific ranking structure, and the risk-aware terms then primarily improve calibration and exposure-sensitive tail behavior. This size-dependent pattern is more informative than a single pooled ``winner'' label.

From an operational perspective, the model therefore supports two separate decisions. A bank can use the personalized score ordering for screening or investigation queues, while the calibrated PD scale supports probability-sensitive decisions such as thresholding and risk-based resource allocation. The threshold is chosen locally because a common cutoff would silently impose the same loss trade-off on heterogeneous portfolios. Importantly, this final decision layer is not transmitted back to the server, so a consortium can share statistical strength without forcing member banks to adopt one universal operating point.

\subsection{Ablation}
The Taiwan three-seed ablation separates mechanisms. Removing bank-local calibration changes AUPRC negligibly (0.5048) but raises ECE from 0.0367 to 0.0825, confirming that the monotone calibrator fixes scale without reordering. Removing bounded risk-aware aggregation raises Cost$_5$ from 0.5224 to 0.5282, while removing the exposure-tail term raises it to 0.5305. These are modest average changes, but their directions are distinct: calibration governs probability scale, whereas the tail and aggregation terms primarily reshape decision loss. Personalization supplies most ranking gain, while calibration and tail/aggregation terms shape probability and loss quality.

\begin{table}[t]
\caption{Taiwan three-seed \race{} component ablation.}
\label{tab:abl}
\centering
\footnotesize
\begin{tabular}{lccc}
\toprule
Variant & AUPRC & ECE$\downarrow$ & Cost$_5\downarrow$\\
\midrule
Full \race{} & .5048 & .0367 & \textbf{.5224}\\
No calibration & .5048 & .0825 & .5334\\
No risk-aware aggregation & \textbf{.5055} & .0344 & .5282\\
No exposure-tail term & .5043 & \textbf{.0339} & .5305\\
\bottomrule
\end{tabular}
\end{table}

\section{Discussion and Limitations}
The results separate three layers often collapsed into one ``performance'' number. Personalization supplies most of the ranking gain over FedAvg; calibration changes PD scale without changing rank; and exposure-tail training changes which errors matter during optimization. A bank may therefore prefer nearly unchanged AUPRC when probability and high-exposure tail reliability improve.

At the server, sample-size weighting is natural for the pooled empirical distribution, but that target need not match every member's risk quality. Our diagnostic therefore applies only a clipped correction when likelihood, calibration, and tail-miss signals indicate poor service. The clipping constants are both optimization and governance parameters because they bound how far the consortium may depart from sample-size proportionality.

The results also suggest a useful diagnostic rule for future federated financial studies. If a proposed method beats FedAvg but loses its advantage against FedAvg-FT, the claimed innovation may simply be personalization. If calibration improves but ranking also changes after a supposedly monotone calibrator, the implementation should be questioned. And if a tail-aware objective reduces only average BCE while exposure-sensitive metrics remain unchanged, its financial interpretation is weak. By reporting all three layers together, our experiments make these failure modes visible rather than allowing one favorable metric to carry the entire claim.

External validity is improved but not exhausted by the SBA study. Three benchmark datasets still use synthetic bank assignment, while SBA supplies observed lender boundaries and a temporal holdout over a U.S. government-guaranteed small-business lending program. This is stronger than a purely simulated consortium, but it is not evidence from a live multi-bank FL deployment and may not transfer unchanged to mortgages, cards, or unsecured consumer lending. Exposure variables also remain proxies: credit limit, loan amount, debt-service exposure, and SBA gross approval are not realized exposure-at-default or loss-given-default. Accordingly, ES90 and Cost$_5$ are machine-learning risk surrogates rather than regulatory capital quantities.

\subsection{Deployment path and governance}
Deployment separates \emph{model governance} from \emph{federation governance}. The former asks whether local PDs remain calibrated and stable; the latter controls what a client may transmit and how strongly diagnostics can alter the shared model. In \racep{}, the server receives only parameters and three diagnostics, while calibration and thresholds remain institution-specific. The clipped $q_k$ interval therefore acts as a transparent consortium control on departure from sample-size weighting.

ECE and TailMiss can also flag local drift and trigger recalibration or adaptation without automatically increasing server weight. This is a deployment implication, not an evaluated claim. FL provides data locality rather than a formal privacy guarantee; secure aggregation or differential privacy remain compatible extensions \cite{bonawitz2017,naresh2026}.

\section{Conclusion}
We presented \racep{}, a risk-calibrated personalized FL framework for heterogeneous credit portfolios. Across three controlled benchmarks and 216,782 SBA loans from 20 real lenders, it remains stronger than matched FedAvg-FT on key out-of-time SBA ranking and exposure-capture measures. Benchmark gains concentrate in calibrated PD quality and exposure-tail loss, while 50-client scaling adds little architectural overhead. Federated financial AI should therefore be tested on natural institutional boundaries and temporal shift, not only synthetic non-IID splits or pooled ranking.

\end{document}